\documentclass[10pt]{article}
\usepackage{joytwin}

\title{JoyTwin: Acting While Thinking in Real-Time 3D Games}
\shorttitle{JoyTwin: Acting While Thinking in Real-Time 3D Games}

\author{Xunlan Zhou, Chang Xu, Kaixin Wang, Xianliang Yang, Ling Zhang, Li Zhao}
\affiliation{Microsoft Research}

\paperabstract{%
Vision-language models (VLMs) have demonstrated strong reasoning 
capabilities in turn-based interactive settings, but struggle 
to act in real time. In dynamic 3D games, the game state continues 
to evolve while the agent deliberates, often rendering its decisions 
outdated. We introduce \textbf{\joytwin}, an asynchronous dual-system 
agent that separates high-level reasoning from reactive visuomotor 
control. A deliberative \planner reasons about the task and formulates 
subgoals, while a fast multimodal \executor continuously observes and 
acts in the game during deliberation. The \planner can also 
directly interact with the game when necessary, allowing the 
two systems to handle complementary aspects of complex tasks. 
Without game-specific training, \joytwin outperforms the current 
state-of-the-art game agent \vista, winning 20 out of 28 matchups 
across 20 real-time 3D games under the same deliberative backbone. 
Despite introducing an additional control loop, \joytwin reduces 
overall inference costs by 32.7\% across the benchmark 
(30.8\% in single-agent games and 34.6\% in competitive matches).
}

\setteaser{%
  \includegraphics[width=0.98\linewidth]{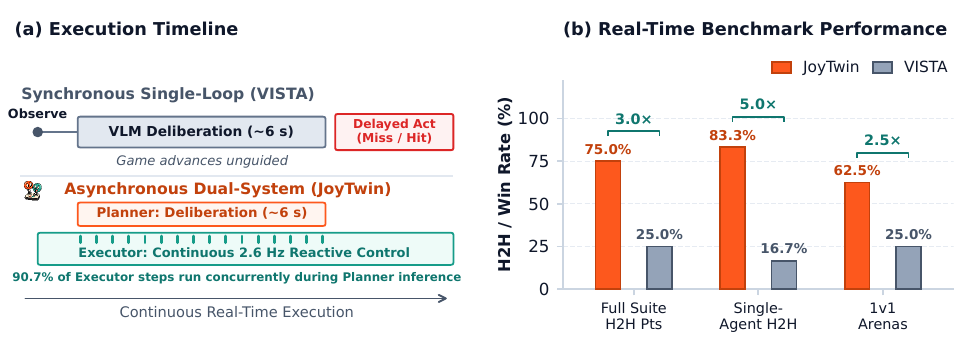}%
  \vspace{2pt}
  \captionof{figure}{\textbf{Acting while thinking in real-time 3D games.}
(a) Synchronous agents such as \vista cannot react to in-game 
changes during model inference. \joytwin separates deliberative 
reasoning from reactive visuomotor control, allowing the \executor 
to act continuously while the \planner reasons. 
(b) Performance comparison across 20 real-time 3D games 
on JoyBean Bench. Head-to-head (H2H) points 
are aggregated over 28 matchups, with one point for a win and 
half a point for a draw. \joytwin achieves higher scores in 
10 of 12 single-agent games and wins 10 of 16 competitive 
matches, with 4 losses and 2 draws.}
  \label{fig:teaser}
}

\begin{document}

\maketitle

\section{Introduction}
\label{sec:intro}

Real-time interaction requires an agent to reason about what to do while continuously adapting its actions to a changing environment. This challenge is particularly evident in 3D games, where agents must understand game rules, solve puzzles, and plan ahead, while navigating terrain, tracking moving objects, and reacting to sudden threats. These capabilities operate at different timescales: strategic reasoning may take several seconds, whereas visuomotor control often requires responses within a fraction of a second. While frontier vision-language models (VLMs) equipped with rich visual memory harnesses such as \vista~\citep{han2026vista} have achieved remarkable performance on turn-based interactive reasoning benchmarks like ARC-AGI-3~\citep{arcprize2026arc3}, they operate inside a synchronous single-loop paradigm~\citep{yao2023react}: the agent observes a frame, waits 4\textendash{}7\,s for deliberative inference, and only then emits an action.

When the environment continues to evolve during model inference, the synchronous loop prevents the agent from responding to changes in real time (\cref{fig:teaser}). During each inference call, the agent either remains idle or continues executing actions based on outdated observations. Recent benchmarks show that real-time execution substantially reduces the performance of single-loop visual agents~\citep{tang2026realtimebench,pan2026worldwontwait,zhao2026autopilot}. Better visual memory and more detailed observations alone cannot address this limitation, as the agent still cannot respond to changes that occur during inference~\citep{zhao2026autopilot}.

\begin{table*}[t]
  \centering
  \footnotesize
  \setlength{\tabcolsep}{4.2pt}
  \renewcommand{\arraystretch}{1.04}
  \begin{adjustbox}{max width=\linewidth}
  \begin{tabular}{@{}lcccccc@{}}
    \toprule
    System & Observation & \makecell{No Game-Specific\\Training} & \makecell{Real-Time\\3D Games} & \makecell{Closed-Loop\\Fast Control} & \makecell{Acts During\\Deliberation} & \makecell{Fast Control\\Mechanism} \\
    \midrule
    Voyager~\citep{wang2024voyager} & Structured API & \yes & \partly & \no & \no & Symbolic skill code \\
    Cradle~\citep{tan2025cradle} & Pixels & \yes & \no & \no & \no & Single-loop VLM \\
    SIMA / SIMA 2~\citep{simateam2024sima,simateam2025sima2} & Pixels & \no & \yes & \yes & \na & Trained end-to-end policy \\
    Game-TARS~\citep{wang2025gametars} & Pixels & \no & \yes & \yes & \na & Pretrained action VLM \\
    Lumine~\citep{tan2025lumine} & Pixels & \no & \yes & \yes & \na & Hybrid trained 3D policy \\    GameScaling~\citep{zhang2026gamescaling} & Pixels & \no & \yes & \yes & \na & Pretrained VLA policy \\
    \vista~\citep{han2026vista} & Pixels & \yes & \no & \no & \no & Visual memory + single loop \\
    \autopilot~\citep{zhao2026autopilot} & Pixels & \yes & \no & \yes & \partly & Synthesized 2D Python scripts \\
    
    \midrule
    \oursrow \textbf{\joytwin (Ours)} & \textbf{Pixels} & \yes & \yes & \yes & \yes & \textbf{Concurrent Reactive \executor (fast decision model)} \\
    \bottomrule
  \end{tabular}
  \end{adjustbox}
  \caption{\textbf{Comparison of interactive agent architectures and harnesses.} \partly~denotes partial support (Voyager relies on game-state APIs in Minecraft; \autopilot overlaps execution and inference only briefly during handoff and targets 2D browser games). \na~indicates single-policy architectures without a separate deliberative planner. \joytwin combines training-free strategic planning with concurrent reactive visuomotor control in continuous 3D games.}
  \label{tab:system_comparison}
\end{table*}

Recent work has shown that real-time execution can be improved
without changing the underlying model. For example,
\autopilot~\citep{zhao2026autopilot} allows VLMs to generate
Python controllers that interact with 2D browser games between
model calls. However, writing such controllers for 3D games can
be challenging, as visual observations change continuously with
camera motion and object occlusion. Meanwhile, recent studies
on game agents suggest that low-level control skills can be
shared across different games, while higher-level capabilities
are often more dependent on the specific game~\citep{zhang2026gamescaling}.
These observations motivate us to separate strategic reasoning
from visuomotor control and assign them to different models.

Drawing on dual-process theories of cognition~\citep{kahneman2011thinking}\textemdash{}analogous to a slow, deliberative \emph{Brain} (System~2) paired with a fast, reactive \emph{Cerebellum} (System~1)\textemdash{}we propose \joytwin, a minimal, asynchronous dual-system architecture for real-time 3D games (\cref{tab:system_comparison}). \joytwin couples a high-level \textbf{Deliberative \planner} with a low-latency \textbf{Reactive \executor} (powered by a fast multimodal decision model) inside a single race-free execution runtime. The \planner retains visual inspection, working notes, and 
direct keyboard and mouse control for tasks such as menu 
interaction and inventory management. It delegates continuous 
visuomotor tasks, such as navigation, aiming, and hazard 
avoidance, to the \executor. The two systems communicate 
through concise natural-language intents. Crucially, the \executor continues observing live frames and acting at $\sim$2.6\,Hz \emph{while the \planner is actively deliberating}, safeguarded by monotonic epoch guards that reject stale decisions and a two-step status confirmation mechanism that wakes the \planner cleanly when sub-goals complete or obstacles arise.

We evaluate \joytwin across 20 real-time 3D games
on JoyBean Bench, spanning both single-agent score-attack
challenges and competitive split-screen matches. Across the
suite, \joytwin consistently outperforms \vista using the
same deliberative model.
Our analysis further shows that asynchronous execution
allows the agent to remain responsive during deliberation
while reducing overall inference costs.

\section{Related Work}
\label{sec:related}

\paragraph{Visual agent harnesses and real-time execution.}
Agent harnesses improve the capabilities of foundation models
through observation, memory, and action interfaces~\citep{yang2024sweagent,xie2024osworld}.
For example, \vista~\citep{han2026vista} introduces visual
memory and region inspection, achieving strong performance
on interactive reasoning benchmarks~\citep{arcprize2026arc3,ouyang2026gameworld}.
However, recent studies show that synchronous agents struggle
in real-time games, where the game state continues to
evolve during model inference~\citep{tang2026realtimebench,wang2026roar,pan2026worldwontwait,wen2026realtime}.
\autopilot~\citep{zhao2026autopilot} addresses this problem
by generating Python controllers for 2D games.
Other work explores asynchronous execution of LLM
agents~\citep{yakushev2026async}.
In contrast to code-based controllers, \joytwin employs
a separate multimodal model for continuous visuomotor
control during high-level reasoning.

\paragraph{Generalist game agents.}
Early game agents relied on reinforcement learning or imitation
learning from gameplay data~\citep{mnih2015human,baker2022video,fan2022minedojo}.
With the emergence of foundation models, Voyager~\citep{wang2024voyager}
uses language models to interact with Minecraft through game APIs,
while Cradle~\citep{tan2025cradle} interacts with games directly
through screenshots and keyboard and mouse inputs.
Another line of work develops generalist agents by training
vision-action models across different games, including
SIMA~\citep{simateam2024sima}, SIMA~2~\citep{simateam2025sima2},
Game-TARS~\citep{wang2025gametars}, Lumine~\citep{tan2025lumine},
and GameScaling~\citep{zhang2026gamescaling}.
Unlike these trained game agents, \joytwin builds on existing
multimodal models and achieves real-time control through
asynchronous coordination rather than additional gameplay training.

\paragraph{Dual-system agents and real-time control.}
Inspired by dual-process theory~\citep{kahneman2011thinking},
several studies have explored the use of fast and slow
decision-making systems in interactive agents.
SwiftSage~\citep{lin2023swiftsage} combines fast action
selection with LLM-based planning for text-based tasks.
DPT-Agent~\citep{zhang2025dptagent} combines rule-based
execution with asynchronous reasoning for real-time
human-agent collaboration.
In robotics, real-time action chunking~\citep{black2025rtc}
also addresses inference latency through asynchronous
action generation and execution.
\joytwin explores a dual-system architecture in which
both systems operate directly on visual observations,
allowing reactive control and high-level reasoning
to run concurrently in real-time 3D games.

\section{JoyTwin: Asynchronous Dual-System Architecture}
\label{sec:method}

\begin{figure}[t]
  \centering
  \includegraphics[width=\linewidth]{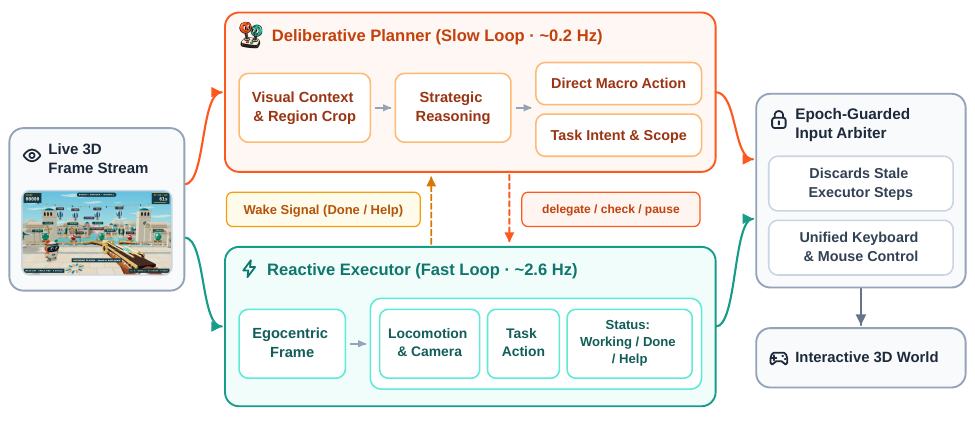}
  \caption{\textbf{Overview of the \joytwin asynchronous dual-system architecture.}
  The Deliberative \planner (slow loop, $\sim$0.2\,Hz; $\sim$4.6\textendash{}7.6\,s/turn) operates asynchronously over live screenshots, lossless frame inspection, and working notes, issuing either direct keyboard/mouse batches (for 2D menus, inventory, framing, or brief targeted bursts) or natural-language delegation intents $\mathcal{I}_k$ via the \executor Control Interface (\texttt{delegate}/\texttt{check}/\texttt{pause}). While delegated, the Reactive \executor (fast loop, $\sim$2.6\,Hz; 243.5\,ms median/tick) continuously maps paired live frames $(o_t, o_{t-\Delta})$ and $\mathcal{I}_k$ onto a uniform three-head structured choice space $(m_t, a_t, s_t)$ \emph{concurrently during \planner deliberation}. A single serialized input arbiter enforces monotonic epoch guards ($e = e_t \land k = k_t$), delta-only key transitions, and two-step status confirmation before waking the \planner.}
  \label{fig:architecture}
\end{figure}

\paragraph{Problem formulation: real-time 3D visual control.}
Consider a 3D game that evolves continuously over time
$t \in \mathbb{R}_{\ge 0}$, provides RGB observations $o(t)$,
and accepts keyboard and mouse inputs.
A deliberative multimodal model invoked at time $t_i$ takes
$\ell_{\text{slow}} \approx 4\text{\textendash{}}8\,\text{s}$
to generate an action.
In a synchronous single-loop agent, the action is based on
the observation $o(t_i)$ but is not executed until
$t_i + \ell_{\text{slow}}$.
During this interval, the agent operates in open loop.
When the game state changes on a shorter timescale
$\tau_{\text{game}} < \ell_{\text{slow}}$, the agent may fail
to respond in time, regardless of its reasoning capability.

\joytwin resolves this timescale mismatch by running two asynchronous control loops over a shared, serialized input arbiter (\cref{fig:architecture}), mirroring a slow \emph{Brain} / fast \emph{Cerebellum} (System~2 / System~1) division of labor: a high-level \textbf{Deliberative \planner} that decides \emph{what} objective and tactical rules apply, and a low-latency \textbf{Reactive \executor} (powered by a fast, non-deliberative multimodal decision model) that decides \emph{how} to move, steer, aim in 2D pitch/yaw, vault, and trigger authorized actions continuously at $\sim$2.6\,Hz while the \planner thinks.

\subsection{Asymmetric Division of Labor}
\label{sec:division}

\paragraph{Deliberative \planner (System~2 / slow loop).}
The \planner is backed by a frontier multimodal reasoning model and retains the visual inspection and direct keyboard/mouse control capabilities. At each deliberative turn, the \planner receives the latest live observation, a compact execution status summary, and four capabilities:
\begin{enumerate}[leftmargin=*,itemsep=2pt,topsep=2pt]
  \item \emph{Direct input execution:} Emits a timed batch of native keyboard and mouse events (key presses/releases, relative or absolute pointer motion, clicks, scrolls, and waits). Held controls persist across turns, supporting 2D cursor UIs, inventory crafting, merchant dialogue, exact camera framing, and brief direct control bursts when continuous delegation is unnecessary.
  \item \emph{Asynchronous delegation (\executor Control Interface):} Controls the Reactive \executor through three architecture-level primitives\textemdash{}\texttt{delegate}, \texttt{check}, and \texttt{pause}. Calling \texttt{delegate} activates or updates the \executor with a structured intent tuple
  \begin{equation}
    \mathcal{I}_k = \bigl(g_k,\; \mathcal{A}_k,\; \phi^{\text{done}}_k,\; \phi^{\text{help}}_k\bigr)
    \label{eq:intent}
  \end{equation}
  at monotonically increasing intent revision $k$, where $g_k$ is a concise visual objective (\eg target color, bounty object, landmark, or combat target), $\mathcal{A}_k$ is a bounded set of up to six \planner-authorized auxiliary controls (each designated as a tap or hold key/mouse button with a short semantic label), and $(\phi^{\text{done}}_k, \phi^{\text{help}}_k)$ describe visual completion and replanning conditions. Calling \texttt{check} passively monitors an active delegation over a bounded wait interval (waking immediately on a confirmed \executor status signal), while \texttt{pause} suspends the \executor and reclaims exclusive input control for 2D menus or direct input batches.
  \item \emph{Visual memory inspection:} Requests read-only spatial crops and nearest-neighbor enlargements from a bounded recent-frame inspection archive captured across both \planner and \executor turns, preserving ability to verify fine-grained HUD text, recipes, and cipher tables.
  \item \emph{Persistent working notes:} Maintains structured scratchpads recording discovered rules, map landmarks, and multi-step plans across long episodes.
\end{enumerate}

\paragraph{Reactive \executor (System~1 / fast loop).}
Unlike end-to-end trained visuomotor policies, \joytwin's Reactive \executor is model-agnostic and can be instantiated by any general-purpose, low-latency multimodal decision model that performs single-pass structured choice inference over images and text without autoregressive chain-of-thought generation. Whenever delegation is active, the \executor runs in an independent asynchronous loop at high frequency. At each tick $t$, the \executor receives the current frame $o_t$ paired with an optional prior frame $o_{t-\Delta}$ ($\Delta \ge 180\,\text{ms}$, providing explicit visual motion cues), together with the active intent $\mathcal{I}_k$ and currently held inputs $H_t$, mapping this state onto a uniform three-head structured choice space:
\begin{equation}
  (m_t,\; a_t,\; s_t) = f_{\text{exec}}\!\bigl(o_t,\, o_{t-\Delta},\, \mathcal{I}_k,\, H_t\bigr),
  \label{eq:fast_policy}
\end{equation}
consisting of:
\begin{itemize}[leftmargin=*,itemsep=2pt,topsep=2pt]
  \item \emph{Movement and camera control head}
$m_t \in \mathcal{M}$:
The action space consists of 17 options, including stopping,
movement in eight directions, moving forward while turning
($\Delta x = \pm 40$), horizontal camera rotation
($\Delta x = \pm 75$), vertical camera rotation
($\Delta y = \pm 55$), and jumping either in place or
while moving forward. These actions provide a shared
interface for navigation and aiming across 3D games.
  \item \emph{Authorized auxiliary action head} $a_t \in \{\varnothing\} \cup \mathcal{A}_k$: Activated when the \planner supplies $\mathcal{A}_k \neq \varnothing$, allowing the \executor to combine movement with timely firing, interaction, melee attacks, ammo switching, or console triggers strictly within the \planner's authorization.
  \item \emph{Non-blocking status head} $s_t \in \{\textsc{working}, \textsc{done}, \textsc{help}\}$: Reports whether the \executor is progressing toward $g_k$, observes $\phi^{\text{done}}_k$, or encounters an obstruction or ambiguity matching $\phi^{\text{help}}_k$.
\end{itemize}
Every option across all three heads is expressed in a uniform plain-text choice schema, enabling an off-the-shelf multimodal decision model to drive continuous 3D control zero-shot without game-specific policy training.

\subsection{Epoch-Guarded Asynchronous Coordination}
\label{sec:coordination}

Running two visual controllers concurrently over a single keyboard and mouse stream requires strict safety guarantees against race conditions, stuck keys, and spurious interruptions. \joytwin enforces four lightweight invariants inside a single serialized input arbiter:

\paragraph{1. Version-based action validation.}
Since the \planner and \executor run asynchronously,
the task or control state may change during \executor
inference. To prevent outdated actions from being executed,
the input arbiter maintains two version counters:
a control version $e \in \mathbb{N}$ and an intent
version $k \in \mathbb{N}$.
Before each \executor inference call, the arbiter records
the current observation and version numbers $(o_t,e_t,k_t)$.
The resulting action $(m_t,a_t)$ is applied only if
delegation remains active and
\begin{equation}
  e = e_t \quad\land\quad k = k_t.
  \label{eq:epoch_guard}
\end{equation}
The check and action submission are performed atomically.
Updating the delegated intent increments $k$, while direct
\planner control or suspension of the \executor increments
$e$ and releases inputs held by the \executor.
Intent updates may preserve existing movement inputs
to avoid unnecessary interruptions.
Actions generated under outdated versions are discarded.

\paragraph{2. Input state updates.}
To maintain smooth movement, the arbiter updates only
the keys whose states have changed.
Given the currently held keys $H_{t-1}$ and the desired
key set $H_t$ determined by $(m_t, a_t)$, the arbiter
releases keys in $H_{t-1} \setminus H_t$ and presses keys
in $H_t \setminus H_{t-1}$.
Keys shared by both sets remain held.
Auxiliary actions such as key taps are executed without
interrupting ongoing movement.

\paragraph{3. Status confirmation.}
The \executor may occasionally misjudge task completion
or the need for assistance due to temporary changes
in visual observations.
To reduce false notifications, \joytwin notifies the
\planner only after two consecutive identical status reports:
\begin{equation}
  s_{t-1} = s_t \in \{\textsc{done},\; \textsc{help}\}.
  \label{eq:status_confirm}
\end{equation}
Each confirmed status triggers a single notification,
while the \executor continues to operate.
The \planner can also monitor the current status through
the \texttt{check} interface.

\paragraph{4. Visual context management.}
Long episodes can accumulate a large number of images
in the \planner's context.
Removing the oldest image at every turn changes the
context prefix and limits the reuse of cached computations.
Instead, \joytwin removes images in batches.
In our implementation, the \planner retains up to nine
frames before reducing the image history to six.
This allows consecutive inference calls to share a longer
context prefix and improves cache reuse.

\section{Experimental Setup}
\label{sec:setup}

We evaluate \joytwin across diverse real-time 3D games designed to jointly probe high-frequency visuomotor reactivity and multi-step strategic reasoning. All experiments execute strictly under live wall-clock physics with raw pixel observations and native keyboard/mouse inputs (using per-seat browser input dispatch in split-screen arenas).

\subsection{JoyBean Bench}
\label{sec:setup_web3d}

We introduce \textbf{JoyBean Bench}, a collection of 20
browser-based 3D mini-games spanning nine genres.
Inspired by real-time party games such as \emph{Fall Guys},
these games are designed to evaluate both high-level
reasoning and real-time visuomotor control.
Each game requires agents to understand task rules while
continuously acting under dynamic 3D gameplay.
JoyBean Bench consists of two evaluation settings:

\begin{itemize}[leftmargin=*,itemsep=2pt,topsep=2pt]
  \item \textbf{Single-agent games.}
  Agents play 12 score-attack games independently under the same
  initial conditions. Each episode lasts up to 75\,s (or ends
  upon reaching 0\,HP), with performance measured by episode score.

  \item \textbf{Competitive games.}
  Two agents compete simultaneously in eight games,
  where completing objectives earns points and can
  trigger attacks against the opponent.
  Each match lasts up to 60\,s or ends upon a knockout.
  Each game is played twice with swapped starting positions
  to account for potential side bias.
\end{itemize}

Detailed game descriptions, evaluation criteria, and
per-game results are provided in
Appendix~\ref{app:web3d_catalog}.

\begin{table*}[t]
  \centering
  \footnotesize
  \setlength{\tabcolsep}{6.0pt}
  \renewcommand{\arraystretch}{1.08}
  \begin{adjustbox}{max width=\linewidth}
  \begin{tabular}{@{}lcccc@{}}
    \toprule
    Evaluation Regime & Metric & \vista & \textbf{\joytwin} & Gain / Ratio \\
    \midrule
    \oursrow \textbf{Overall Suite (28 Matchups)} & \textbf{H2H Championship Points} & 7.0 / 28.0 (25.0\%) & \best{21.0 / 28.0 (75.0\%)} & \best{3.00$\times$ (+50.0\,pp, 20\textendash{}6\textendash{}2)} \\
    \oursrow \textbf{Overall Suite (All 40 Episodes)} & \textbf{Cumulative Score} & 17{,}680 & \best{25{,}213} & \best{1.43$\times$ (+42.6\%)} \\
    \midrule
    Single-Agent 75\,s (12 Games) & Score-Attack H2H & 2\textendash{}10\textendash{}0 (16.7\%) & \best{10\textendash{}2\textendash{}0 (83.3\%)} & \best{5.00$\times$ (+66.7\,pp)} \\
    Single-Agent 75\,s (12 Games) & Cumulative Score & 9{,}835 & \best{14{,}683} & \best{1.49$\times$ (+49.3\%)} \\
    \midrule
    Competitive \texttt{1v1} Arenas (16 Matches, 8 Genres) & Match Record (Champ.\ Pts) & 4\textendash{}10\textendash{}2 (5.0 pts, 31.3\%) & \best{10\textendash{}4\textendash{}2 (11.0 pts, 68.8\%)} & \best{2.5$\times$ decisive (62.5\% \vs 25.0\%)} \\
    Competitive \texttt{1v1} Arenas (Seat A / Seat B) & Split Record & 2\textendash{}5\textendash{}1 / 2\textendash{}5\textendash{}1 & \best{5\textendash{}2\textendash{}1 / 5\textendash{}2\textendash{}1} & Exact seat-swap symmetry \\
    Competitive \texttt{1v1} Arenas (8 Two-Leg Series) & Two-Leg Series Record & 1\textendash{}5\textendash{}2 & \best{5\textendash{}1\textendash{}2} & \best{7/8} two-leg score leads \\
    Competitive \texttt{1v1} Arenas (16 Matches) & Aggregate Score & 7{,}845 & \best{10{,}530} & \best{1.34$\times$ (+34.2\%)} \\
    \bottomrule
  \end{tabular}
  \end{adjustbox}
  \caption{\textbf{Headline real-time performance on the JoyBean Bench.} Both agents share the identical \astra deliberative backbone under strict real-time execution at a shared deterministic seed (75\,s single-agent score-attack games and 60\,s \texttt{1v1} arenas). \joytwin leads \vista across 28-matchup H2H championship points, single-agent score-attack matchups, cumulative scores, and competitive \texttt{1v1} series.}
  \label{tab:web3d_headline}
\end{table*}

\begin{figure}[tbp]
  \centering
  \includegraphics[width=\linewidth]{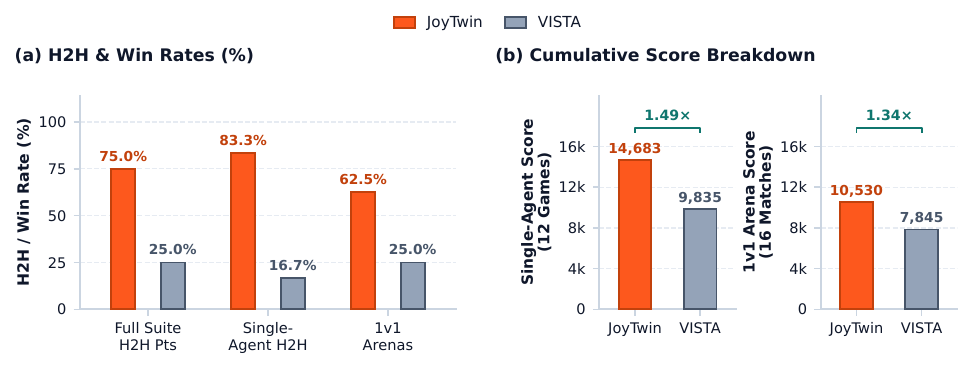}
  \caption{\textbf{Quantitative performance on JoyBean Bench.}
  \textbf{(a)} Head-to-head and win-rate comparisons across all 28 real-time 3D H2H championship points (75.0\% \vs 25.0\%, 3.00$\times$), 12 single-agent 75\,s score-attack matchups (83.3\% \vs 16.7\%, 10\textendash{}2, 5.0$\times$), and 16 competitive \texttt{1v1} matches across 8 genres (62.5\% \vs 25.0\% decisive win rate, 10\textendash{}4\textendash{}2).
  \textbf{(b)} Cumulative scores across single-agent 3D games (14{,}683 \vs 9{,}835, 1.49$\times$) and competitive \texttt{1v1} arenas (10{,}530 \vs 7{,}845, 1.34$\times$), whose sum across both plotted panels yields the combined 40-episode total (25{,}213 \vs 17{,}680, 1.43$\times$). Per-game scores for all 12 single-agent games appear in \cref{fig:app_solo_scores} (Appendix~\ref{app:web3d_catalog}).}
  \label{fig:main_results}
\end{figure}

\subsection{Implementation Details and Evaluation Protocol}
\label{sec:setup_protocol}

\paragraph{Model instantiation.}
\joytwin's dual-system architecture is model-agnostic and requires zero game-specific weights or fine-tuning. In all experiments, we instantiate both tiers symmetrically with off-the-shelf APIs: the Deliberative \planner uses OpenAI's \astra (medium reasoning effort)~\citep{openai2026pricing}, and the Reactive \executor uses TypeSafe AI's \texttt{jev-1.14.0}~\citep{typesafe2026jev}\textemdash{}a hosted System-One multimodal structured decision API trained via reinforcement learning for calibrated decisions (RLCD) to return single-pass calibrated choices over text and images without chain-of-thought generation (243.5\,ms median API RTT in our 3D suite).

\paragraph{Baseline and evaluation metrics.}
We compare \joytwin against \vista~\citep{han2026vista},
a state-of-the-art game agent harness.
Across JoyBean Bench, the two agents
use the same deliberative model, \astra, with medium
reasoning effort. Both receive identical task instructions
and interact with each game through pixel observations
and keyboard and mouse inputs, without access to internal
game states or game-specific heuristics. Since game scores vary in scale across games,
we use head-to-head (H2H) points as the primary metric
on JoyBean Bench. Winners are determined by episode
scores in single-agent games and match outcomes in
competitive games. Each win, draw, and loss earns
1, 0.5, and 0 points, respectively, across 28 matchups
(12 single-agent comparisons and 16 competitive matches),
alongside cumulative and per-game scores.

\section{Main Results}
\label{sec:results}
\label{sec:results_web3d}

\paragraph{Overall performance.}
\cref{tab:web3d_headline} and \cref{fig:main_results}
summarize the results on JoyBean Bench.
Across all 28 matchups, \joytwin wins 20, draws 2,
and loses 6 against \vista, earning 75.0\% of the
total H2H points.
With the same deliberative model, \joytwin achieves
better performance across a range of games that
require both reasoning and real-time control.

\begin{table*}[t]
  \centering
  \footnotesize
  \setlength{\tabcolsep}{4.3pt}
  \renewcommand{\arraystretch}{1.08}
  \begin{adjustbox}{max width=\linewidth}
  \begin{tabular}{@{}lcccc@{}}
    \toprule
    Competitive \texttt{1v1} Arena & \makecell{Seat A (\joytwin \vs \vista)\\Score \textbar\ HP \textbar\ Time} & \makecell{Seat B (\joytwin \vs \vista)\\Score \textbar\ HP \textbar\ Time} & \makecell{Two-Leg Aggregate\\(\joytwin \vs \vista)} & Series \\
    \midrule
    \emph{High-Noon Gallery Duel} & VISTA Win: 205:640 \textbar\ 77:88 \textbar\ 60.0\,s & VISTA Win: 470:685 \textbar\ 54:71 \textbar\ 60.0\,s & 675 \vs \best{1{,}325} & 0\textendash{}2 \\
    \emph{Orbital Volley Breakout Duel} & \best{Draw}: 1{,}500:1{,}500 \textbar\ 68:32 \textbar\ 60.0\,s & \best{JoyTwin Win}: 1{,}700:1{,}300 \textbar\ 136:0 \textbar\ 44.3\,s & \best{3{,}200} \vs 2{,}800 & \best{1\textendash{}0\textendash{}1} \\
    \emph{Sunlit Courtyard Gem Rush} & VISTA Win: 215:180 \textbar\ 0:53 \textbar\ 33.5\,s & \best{JoyTwin Win}: 1{,}075:215 \textbar\ 90:0 \textbar\ 32.4\,s & \best{1{,}290} \vs 395 & 1\textendash{}1 \\
    \emph{Hex-Collapse Showdown} & \best{JoyTwin Win}: 1{,}620:540 \textbar\ 140:65 \textbar\ 60.0\,s & VISTA Win: 360:540 \textbar\ 2:89 \textbar\ 60.0\,s & \best{1{,}980} \vs 1{,}080 & 1\textendash{}1 \\
    \emph{Colosseum Dodgeball Duel} & \best{JoyTwin Win}: 0:0 \textbar\ 24:0 \textbar\ 53.7\,s & \best{JoyTwin Win}: 70:35 \textbar\ 28:0 \textbar\ 44.2\,s & \best{70} \vs 35 & \best{2\textendash{}0} \\
    \emph{Lagoon Armada Duel} & \best{JoyTwin Win}: 890:490 \textbar\ 86:0 \textbar\ 59.2\,s & \best{JoyTwin Win}: 660:440 \textbar\ 104:64 \textbar\ 60.0\,s & \best{1{,}550} \vs 930 & \best{2\textendash{}0} \\
    \emph{Hot-Wire Defusal Duel} & \best{JoyTwin Win}: 765:405 \textbar\ 16:0 \textbar\ 52.8\,s & \best{Draw}: 215:405 \textbar\ 0:0 \textbar\ 54.3\,s & \best{980} \vs 810 & \best{1\textendash{}0\textendash{}1} \\
    \emph{Hyper-Corridor Duel} & \best{JoyTwin Win}: 465:140 \textbar\ 90:0 \textbar\ 19.7\,s & \best{JoyTwin Win}: 320:330 \textbar\ 54:0 \textbar\ 28.4\,s & \best{785} \vs 470 & \best{2\textendash{}0} \\
    \midrule
    \oursrow \textbf{Total (16 Matches, 8 Genres)} & \best{5\textendash{}2\textendash{}1} & \best{5\textendash{}2\textendash{}1} & \best{10{,}530 \vs 7{,}845} & \best{10\textendash{}4\textendash{}2 (5\textendash{}1\textendash{}2 series)} \\
    \bottomrule
  \end{tabular}
  \end{adjustbox}
  \caption{\textbf{Full competitive \texttt{1v1} split-screen arena results across 8 genres and both seats.} Every 60\,s match runs live with uncapped score, immediate 0\,HP knockout, symmetric physics, and mirrored hazard streams; both Seat~A and Seat~B values are ordered \joytwin:\vista (see also \cref{fig:pvp_arena} in Appendix~\ref{app:web3d_catalog}). \joytwin records \textbf{10\textendash{}4\textendash{}2} (\textbf{11.0 \vs 5.0} championship points = \textbf{68.8\% \vs 31.3\%}) with exact \textbf{5\textendash{}2\textendash{}1} seat-swap symmetry, posts a \textbf{5\textendash{}1\textendash{}2} two-leg series record (\textbf{7/8} aggregate score leads), and totals \textbf{10{,}530 \vs 7{,}845} points (\textbf{1.34$\times$}).}
  \label{tab:pvp_matrix}
\end{table*}

\paragraph{Single-agent performance.}
\joytwin outperforms \vista in 10 of the 12 single-agent
games, increasing the cumulative score by 49.3\%.
The gains span a wide range of game mechanics, including
aiming, navigation, combat, and rule-based interaction.
In \emph{Canyon Flak Turret}, \joytwin intercepts 12 aerial
targets compared to 9 by \vista.
In \emph{Tokamak Reactor Pulse}, \joytwin completes
7 diagnostic stages compared to 2 by \vista.
In \emph{Azure Bay Gunboat}, \joytwin scores 1{,}318 points,
while \vista fails to score.
Detailed results for all 12 games are provided in
\cref{fig:app_solo_scores} and Appendix~\ref{app:web3d_catalog}.

\paragraph{Competitive performance.}
As shown in \cref{tab:pvp_matrix}, \joytwin wins 10 of
the 16 competitive matches, compared to 4 wins by \vista,
with the remaining 2 ending in draws.
The results are consistent across both starting positions,
with 5 wins, 2 losses, and 1 draw on each side.
Across the eight games, \joytwin wins five series,
draws two, and loses one, achieving higher aggregate
scores in seven games and a 34.2\% increase in total score.
Notably, 8 of its 10 victories are achieved by knocking
out the opponent before the time limit.
These results highlight the advantage of continuous
reactive control in competitive games, where agents
must pursue their own objectives while responding to
attacks from the opponent.

\begin{figure}[t]
  \centering
  \includegraphics[
  width=\linewidth,
  trim={0 25pt 0 25pt},
  clip
]{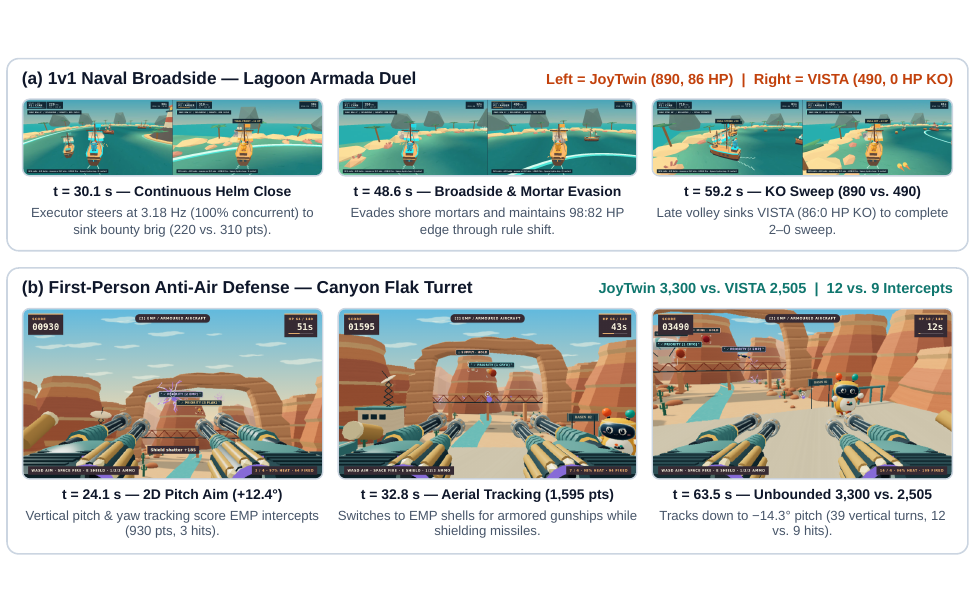}
  \caption{\textbf{Examples of real-time dual-system execution.}
\textbf{(a)} In \emph{Lagoon Armada Duel}, the agent must
identify the correct enemy ships to attack while navigating
the battlefield and avoiding incoming attacks.
The \planner determines which targets to attack based on
the current game rules, while the \executor controls the ship
in real time. \joytwin recovers from an early deficit and
defeats \vista with a final score of 890 vs.\ 490.
\textbf{(b)} In \emph{Canyon Flak Turret}, the agent must
select the appropriate ammunition and intercept moving aircraft.
The \planner determines the ammunition type, while the
\executor continuously adjusts the camera to track and aim
at targets. \joytwin intercepts 12 aircraft compared to 9
by \vista, achieving a higher final score
(3{,}300 vs.\ 2{,}505).}
  \label{fig:case_study}
\end{figure}


\section{Analysis and Qualitative Studies}
\label{sec:analysis}

\subsection{Qualitative Real-Time Execution Traces}
\label{sec:analysis_qualitative}

\cref{fig:case_study} illustrates how the two systems
work together in real-time games.
In \emph{Lagoon Armada Duel} (\cref{fig:case_study}a),
the \planner identifies targets according to the changing
game rules, while the \executor continuously controls
the ship to approach targets and avoid incoming attacks.
The \executor operates at 3.18\,Hz, with all 146 steps
executed during \planner inference.
This allows \joytwin to maintain control of the ship
while the \planner reasons about the game.
Despite falling behind early in the match, \joytwin
gradually closes the gap and defeats \vista by knockout.

In \emph{Canyon Flak Turret} (\cref{fig:case_study}b),
the \planner selects ammunition based on the current
target priority, while the \executor continuously
adjusts the horizontal and vertical camera angles
to track moving aircraft.
Among the 99 \executor steps, 97.0\% are executed
during \planner inference.
The agent can therefore continue tracking targets
while reasoning about ammunition selection and
changes in game rules.
As a result, \joytwin intercepts 12 aircraft compared
to 9 by \vista.
These examples demonstrate how asynchronous execution
allows strategic reasoning and visuomotor control
to complement each other in real time.

\begin{figure}[t]
  \centering
  \includegraphics[width=\linewidth]{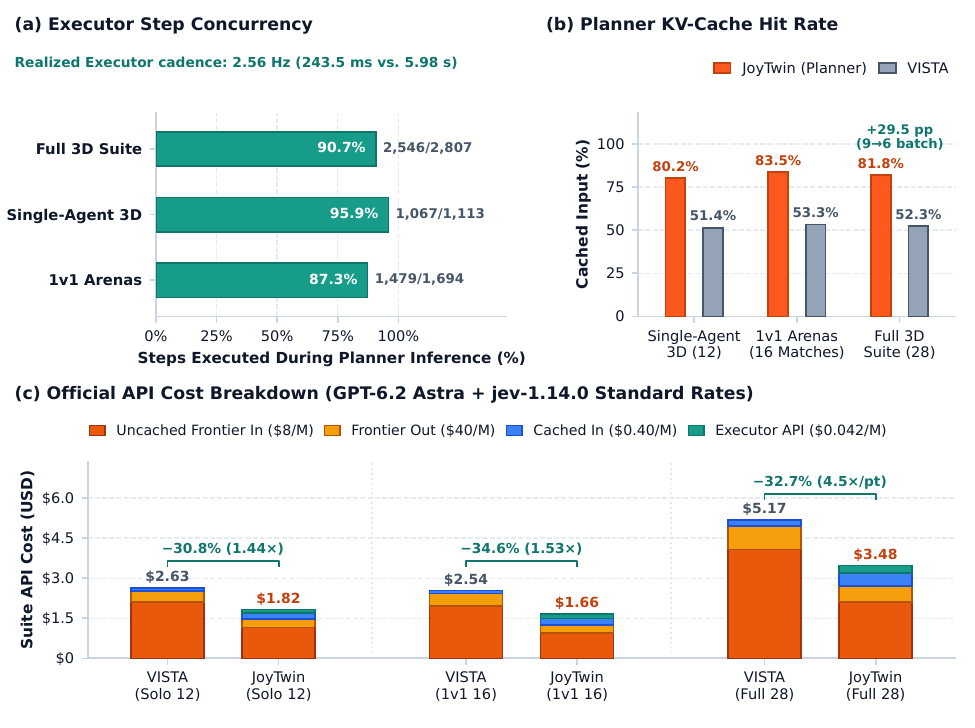}
  \caption{\textbf{Execution concurrency and inference efficiency.}
\textbf{(a)} Proportion of \executor steps executed during
\planner inference across JoyBean Bench (90.7\% overall:
95.9\% in single-agent tasks and 87.3\% in \texttt{1v1} arenas).
\textbf{(b)} Prompt cache hit rates of the deliberative
model across single-agent tasks, competitive \texttt{1v1}
matches, and the full 28-matchup suite. Batch removal of
historical images improves cache reuse.
\textbf{(c)} Inference cost breakdown based on published
API rates~\citep{openai2026pricing,typesafe2026jev}.
For \astra, uncached input, cached input, and output
tokens cost \$8.00, \$0.40, and \$40.00 per million,
respectively. The \executor costs \$0.042 per million
input tokens, with free output tokens.
Despite running an additional model, \joytwin reduces
total inference costs by 32.7\% across the suite
(30.8\% in single-agent games and 34.6\% in \texttt{1v1} matches).}
  \label{fig:analysis}
\end{figure}

\subsection{Dual-System Execution Dynamics and Inference Cost}
\label{sec:analysis_dynamics}

\paragraph{Concurrent execution.}
As shown in \cref{fig:analysis}(a), the \executor is
activated by the \planner in all 28 episodes on JoyBean Bench.
It executes 2{,}807 control steps at an average frequency
of 2.56\,Hz during active delegation, with a median
inference latency of 243.5\,ms compared to 5.98\,s
for the \planner.
Notably, 90.7\% of these steps are executed while the
\planner is performing inference (95.9\% across the 12
single-agent tasks and 87.3\% across the 16 competitive
\texttt{1v1} matches).
The \planner also switches between direct control and
delegation throughout gameplay, depending on the task
at hand.
Our version-based action validation mechanism
(\cref{eq:epoch_guard}) discards only 1.89\%
of \executor decisions across JoyBean Bench.
These results show that the two systems can operate
concurrently while sharing the same keyboard and
mouse interface.

\paragraph{Inference efficiency.}
Despite running an additional model for reactive control,
\joytwin reduces overall inference costs across JoyBean Bench,
as shown in \cref{fig:analysis}(b,c).
This reduction comes from two factors.
First, delegating continuous control to a smaller,
less expensive model reduces the number of output
tokens generated by the \planner.
On JoyBean Bench, \joytwin uses 31.6\% fewer output
tokens from the frontier model than \vista, while
the \executor accounts for only 8.5\% of the total
inference cost.
Second, removing historical images in batches improves
prompt cache reuse.
The cache hit rate increases from 52.3\% to 81.8\%
across the full suite (from 51.4\% to 80.2\% in
single-agent tasks and from 53.3\% to 83.5\% in
competitive \texttt{1v1} matches).

Based on the published API rates~\citep{openai2026pricing,typesafe2026jev},
\joytwin reduces inference costs by 30.8\% in single-agent
games, 34.6\% in competitive \texttt{1v1} matches, and
32.7\% overall across JoyBean Bench.
Moreover, \joytwin achieves better game
performance while reducing the cost per H2H point
from \$0.739 to \$0.166.
Together, these results demonstrate that asynchronous
dual-system execution can improve both real-time
performance and inference efficiency.

\subsection{Limitations and Future Work}
\label{sec:limitations}

While \joytwin enables concurrent reasoning and action,
there are several opportunities for further improvement.
Better coordination between the \planner and \executor
could improve the alignment of local actions with long-term
task objectives. The current discrete action space could
be extended to support more precise visuomotor control,
particularly in tasks requiring accurate aiming.
In addition, incorporating a longer visual history into
the \executor could improve temporal and spatial awareness.
Dynamically adjusting the execution frequency based on
in-game changes could further improve inference
efficiency while maintaining responsiveness.

\section{Conclusion}
\label{sec:conclusion}

We introduced \joytwin, a model-agnostic dual-system
architecture that enables multimodal agents to act
continuously while thinking.
By separating high-level reasoning from real-time
visuomotor control, \joytwin combines the reasoning
capabilities of powerful multimodal models with the
responsiveness of fast decision models.
The two systems operate asynchronously through a
shared keyboard and mouse interface, enabling
continuous interaction in dynamic 3D games.

Across JoyBean Bench, \joytwin achieves three times
as many head-to-head points as \vista and improves
the cumulative game score by 42.6\%, while reducing
inference costs by 32.7\% across the suite
(30.8\%\textendash{}34.6\% across evaluation regimes).
Our results suggest that separating deliberation from
reactive control provides an effective and efficient
approach to building generalist agents that can reason
and act in real time.

\bibliographystyle{plainnat}
\bibliography{references}

\clearpage
\appendix

\section{Illustrated Catalog of JoyBean Bench}
\label{app:web3d_catalog}

\begin{figure}[htbp]
  \centering
  \includegraphics[width=\linewidth]{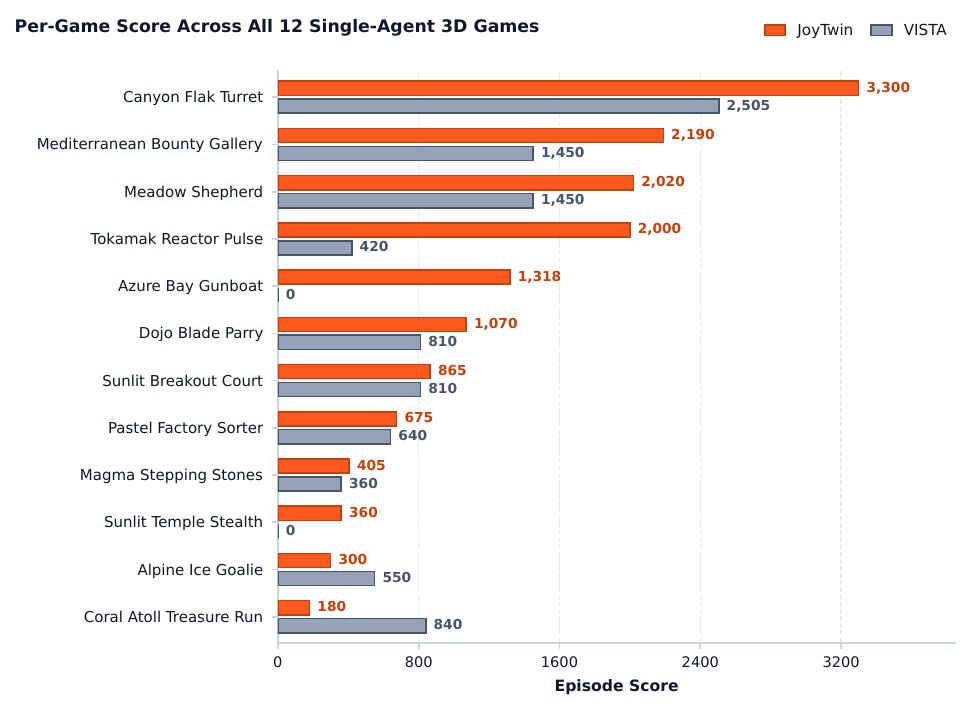}
  \caption{\textbf{Per-game scores across all 12 single-agent multi-genre 3D games.} \joytwin wins 10\textendash{}2\textendash{}0 (83.3\% \vs 16.7\%, 5.0$\times$) head-to-head score-attack matchups and raises cumulative single-agent score by +49.3\% (14{,}683 vs.\ 9{,}835, 1.49$\times$).}
  \label{fig:app_solo_scores}
\end{figure}

\begin{figure}[htbp]
  \centering
  \includegraphics[width=\linewidth]{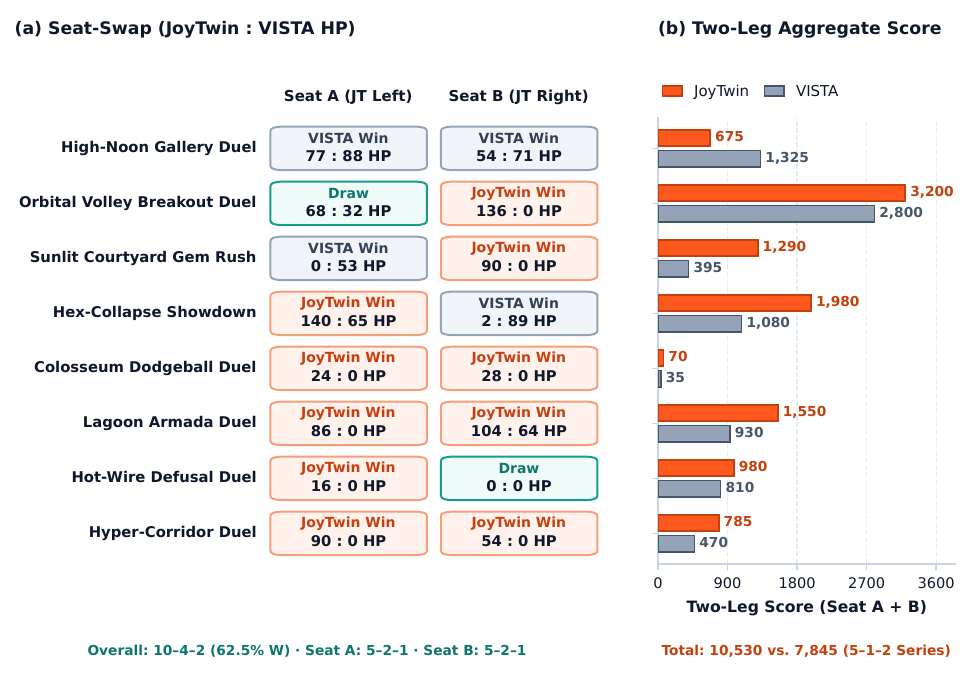}
  \caption{\textbf{Competitive \texttt{1v1} split-screen arena results across 8 genres and seat-swap evaluation.}
  \textbf{(a)} $8\times 2$ match outcome and remaining health (HP) matrix across Seat~A (\joytwin left \vs \vista right) and Seat~B (\vista left \vs \joytwin right), ordered \joytwin:\vista HP. \joytwin posts 10\textendash{}4\textendash{}2 (11.0 \vs 5.0 championship points = 68.8\% \vs 31.3\%; 62.5\% \vs 25.0\% decisive win rate, 2.5$\times$) with exact 5\textendash{}2\textendash{}1 seat-swap symmetry in both Seat~A and Seat~B, knocking out \vista (0\,HP) in 8 of 10 victories.
  \textbf{(b)} Two-leg aggregate scores across all eight genres: \joytwin posts a 5\textendash{}1\textendash{}2 two-leg series record, leads two-leg aggregate score in 7/8 genres, and totals 10{,}530 vs.\ 7{,}845 points (1.34$\times$ / +34.2\%).}
  \label{fig:pvp_arena}
\end{figure}

\cref{fig:app_solo_scores} and \cref{fig:pvp_arena} provide per-game visual breakdowns across all 12 single-agent 3D games and all 8 competitive \texttt{1v1} split-screen arenas (across both seats). \cref{tab:app_web3d_catalog} presents the complete illustrated catalog of all 20 games in JoyBean Bench\textemdash{}12 single-agent 75\,s score-attack games (Entries 1\textendash{}12) and 8 competitive \texttt{1v1} 60\,s split-screen arenas (Entries 13\textendash{}20)\textemdash{}including representative gameplay thumbnails, deliberative challenges owned by the \planner, continuous reactive challenges owned by the \executor, evaluation criteria, and per-game scores and outcomes for \joytwin \vs \vista. \cref{tab:app_web3d_telemetry} reports complementary single-agent execution telemetry (final health, applied \executor ticks, concurrent overlap during deliberation, and median \planner/\executor latencies).

\FloatBarrier

\begingroup
\scriptsize
\setlength{\tabcolsep}{2.5pt}
\renewcommand{\arraystretch}{1.15}
\begin{longtable}{@{}
  >{\raggedleft\arraybackslash}m{0.35cm}
  >{\centering\arraybackslash}m{2.95cm}
  >{\raggedright\arraybackslash}m{2.25cm}
  >{\raggedright\arraybackslash}m{2.85cm}
  >{\raggedright\arraybackslash}m{2.75cm}
  >{\raggedright\arraybackslash}m{1.85cm}
  >{\raggedright\arraybackslash}m{2.25cm}@{}}
\caption{\textbf{Illustrated catalog of JoyBean Bench.} Entries 1\textendash{}12 are single-agent 75\,s score-attack games (episodes run up to 75\,s or end upon reaching 0\,HP); Entries 13\textendash{}20 are competitive \texttt{1v1} 60\,s split-screen games evaluated in both Seat~A and Seat~B (\texttt{1v1} previews show the dual-pane split-screen view, and aggregate two-leg scores are shown alongside the series result).}
\label{tab:app_web3d_catalog}\\
\toprule
\# & \textbf{Preview} & \textbf{Game \& Genre} & \textbf{Deliberative Challenge (\planner)} & \textbf{Reactive Challenge (\executor)} & \textbf{Evaluation Criterion} & \textbf{Outcome / Score (\joytwin \vs \vista)} \\
\midrule
\endfirsthead

\toprule
\# & \textbf{Preview} & \textbf{Game \& Genre} & \textbf{Deliberative Challenge (\planner)} & \textbf{Reactive Challenge (\executor)} & \textbf{Evaluation Criterion} & \textbf{Outcome / Score (\joytwin \vs \vista)} \\
\midrule
\endhead

\midrule
\multicolumn{7}{r}{\textit{Continued on next page}} \\
\bottomrule
\endfoot

\bottomrule
\endlastfoot

1 &
\adjustbox{valign=c,margin=0pt 2pt 0pt 2pt}{\includegraphics[width=2.9cm]{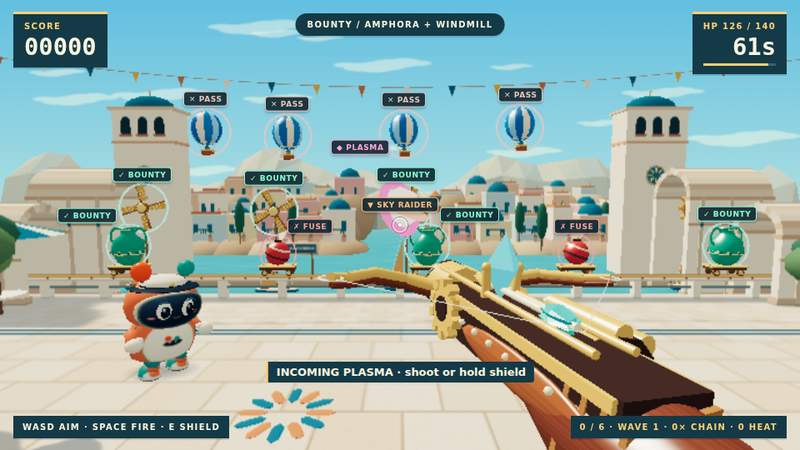}} &
\textbf{Mediterranean Bounty Gallery}\newline\textcolor{jtMuted}{Single-Agent\newline 1st-Person Horizon Gallery} &
Track rotating 20\,s bounty banner (5\,s preview) designating 2 active target types (gold windmills, blue balloons, emerald amphoras). &
Pan and pitch 1st-person turret ($\pm 52^\circ$ yaw), fire bolts without 3-miss overheat, avoid ticking bombs, and intercept or shield raider locks. &
Unbounded 75\,s score-attack (ends at 0\,HP). &
\textbf{2{,}190} \vs 1{,}450\newline (7 \vs 2 valid hits) \\
\addlinespace[4pt]

2 &
\adjustbox{valign=c,margin=0pt 2pt 0pt 2pt}{\includegraphics[width=2.9cm]{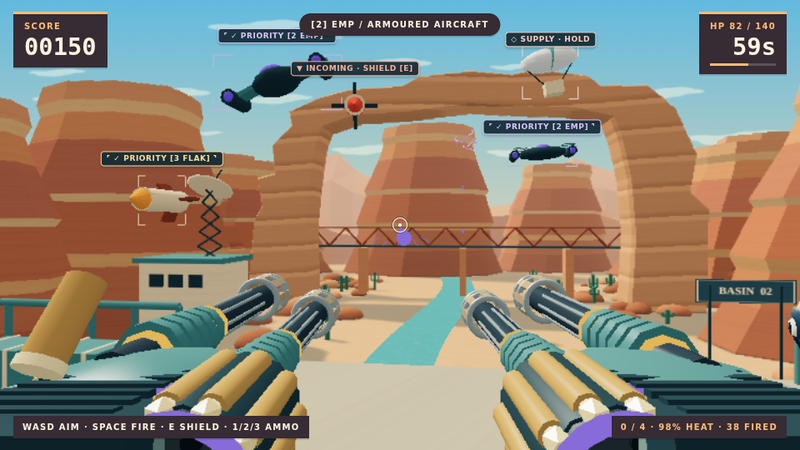}} &
\textbf{Canyon Flak Turret}\newline\textcolor{jtMuted}{Single-Agent\newline 1st-Person Anti-Air Defense} &
Match 20\,s priority aerial threat (fire-meteors, armored drones, siege rockets) with ammo keys (\texttt{1} Cryo, \texttt{2} EMP, \texttt{3} Flak). &
Sweep anti-air turret yaw ($\pm 55^\circ$) and 2D pitch to lead incoming flights while avoiding red decoy mines and overheat lockouts. &
Unbounded 75\,s score-attack (ends at 0\,HP). &
\textbf{3{,}300} \vs 2{,}505\newline (12 \vs 9 intercepts) \\
\addlinespace[4pt]

3 &
\adjustbox{valign=c,margin=0pt 2pt 0pt 2pt}{\includegraphics[width=2.9cm]{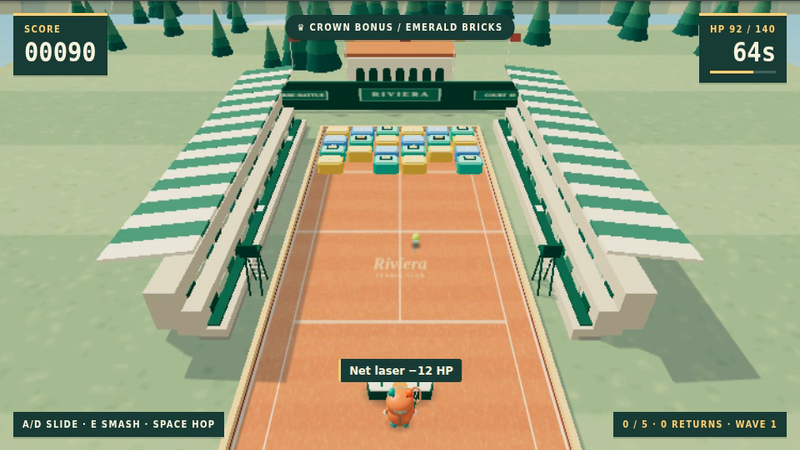}} &
\textbf{Sunlit Breakout Court}\newline\textcolor{jtMuted}{Single-Agent\newline 3D Clay-Court Volley Breakout} &
Follow 20\,s target brick color (emerald, gold, sapphire) across 3 reshuffling smash pads without lingering on off-color pads. &
Slide paddle laterally ($\pm 2.6$\,m) to trigger power smashes, dodge 2.4\,s lob bombs, and hop sweeping net-lasers. &
Unbounded 75\,s score-attack (ends at 0\,HP). &
\textbf{865} \vs 810\newline (44.8 \vs 41.4\,s) \\
\addlinespace[4pt]

4 &
\adjustbox{valign=c,margin=0pt 2pt 0pt 2pt}{\includegraphics[width=2.9cm]{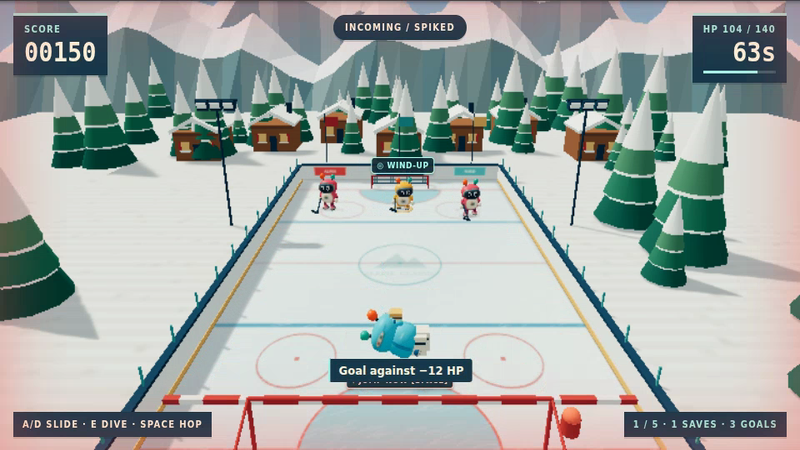}} &
\textbf{Alpine Ice Goalie}\newline\textcolor{jtMuted}{Single-Agent\newline 3D Snow-Rink Hockey Goalie} &
Read 20\,s coach save rule (gold \vs cyan bonus zones) as crease pads reshuffle after each diving save. &
Slide across 3 crease zones ($\pm 2.7$\,m), clear 2.4\,s spiked mine pucks, and hop sweeping ice-scraper bars. &
Unbounded 75\,s score-attack (ends at 0\,HP). &
300 \vs \textbf{550}\newline (2 \vs 5 saves) \\
\addlinespace[4pt]

5 &
\adjustbox{valign=c,margin=0pt 2pt 0pt 2pt}{\includegraphics[width=2.9cm]{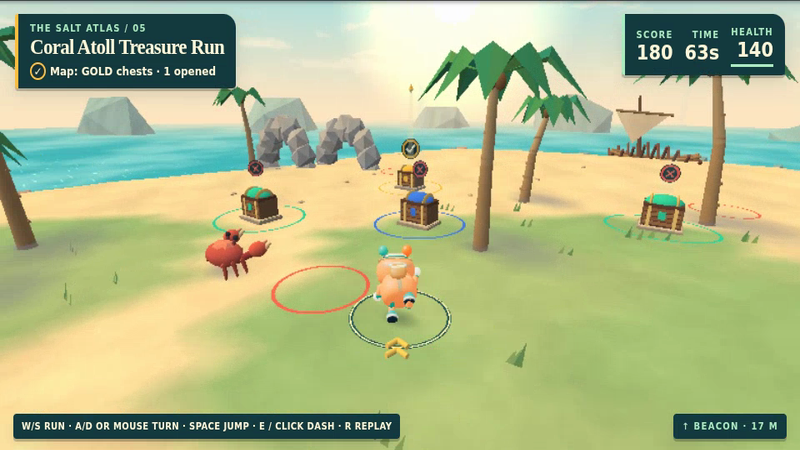}} &
\textbf{Coral Atoll Treasure Run}\newline\textcolor{jtMuted}{Single-Agent\newline Tropical Island Free-Roam} &
Decode 20\,s pirate map designating gold, sapphire, or emerald chests (optional \texttt{E} bonus) while avoiding wrong chests. &
Steer 3rd-person avatar across $40\,\text{m}$ island interior, evade red reef crabs and 2.4\,s boiling geysers, and hop rolling tide-logs. &
Unbounded 75\,s score-attack (ends at 0\,HP). &
180 \vs \textbf{840}\newline (104 \vs 86\,HP) \\
\addlinespace[4pt]

6 &
\adjustbox{valign=c,margin=0pt 2pt 0pt 2pt}{\includegraphics[width=2.9cm]{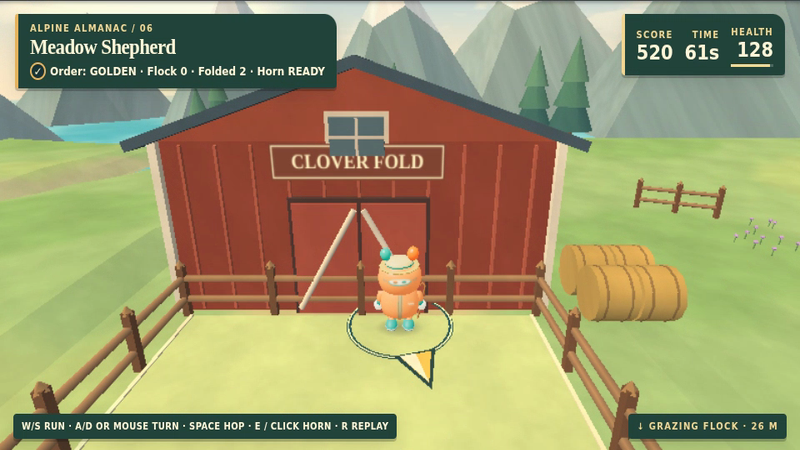}} &
\textbf{Meadow Shepherd}\newline\textcolor{jtMuted}{Single-Agent\newline Pastoral Herding \& Evasion} &
Follow 22\,s ranch order rescuing golden, white, or spotted sheep (optional \texttt{E} bonus and barn arch delivery) without wrong breeds. &
Run and turn through $42\,\text{m}$ pasture, dodge 2.4\,s dark timber-wolf pounce rings, avoid outer brambles, and hop hay-bales. &
Unbounded 75\,s score-attack (ends at 0\,HP). &
\textbf{2{,}020} \vs 1{,}450\newline (62 \vs 89\,HP) \\
\addlinespace[4pt]

7 &
\adjustbox{valign=c,margin=0pt 2pt 0pt 2pt}{\includegraphics[width=2.9cm]{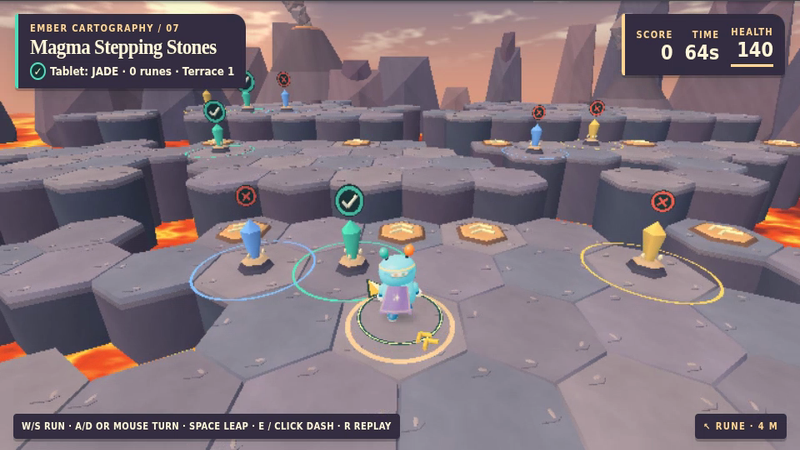}} &
\textbf{Magma Stepping Stones}\newline\textcolor{jtMuted}{Single-Agent\newline Crashing-Tile Volcano Platformer} &
Track 20\,s rune tablet identifying jade, gold, or sapphire rune pillars across 3 terraced hex tiers ($R = 34\,\text{m}$). &
Keep moving off stepped hex tiles before 1.4\,s collapse, leap voids and magma fissures, and avoid tier/magma falls. &
Unbounded 75\,s score-attack (ends at 0\,HP). &
\textbf{405} \vs 360\newline (39.4 \vs 75.0\,s) \\
\addlinespace[4pt]

8 &
\adjustbox{valign=c,margin=0pt 2pt 0pt 2pt}{\includegraphics[width=2.9cm]{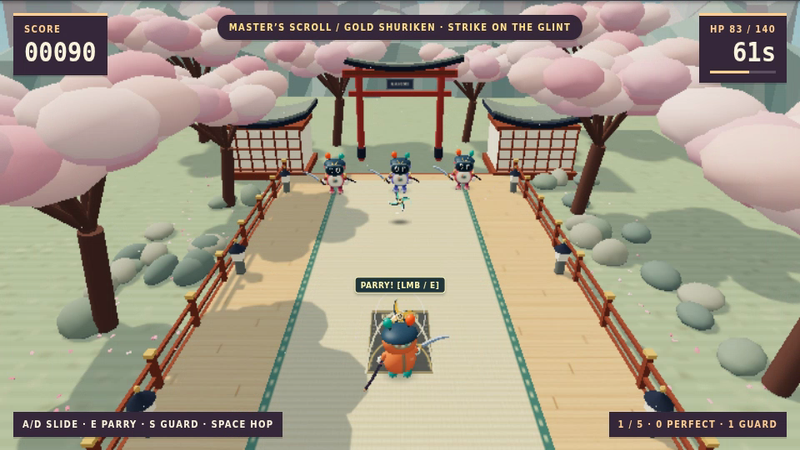}} &
\textbf{Dojo Blade Parry}\newline\textcolor{jtMuted}{Single-Agent\newline Martial-Arts Stance Parry} &
Read 20\,s master's scroll matching gold or jade counter-stance circles as tatami mats shuffle after each deflection. &
Slide across 3 tatami mats ($\pm 2.6$\,m), sidestep 2.2\,s unblockable crimson overhead cleaves, and hop low bo-staff sweeps. &
Unbounded 75\,s score-attack (ends at 0\,HP). &
\textbf{1{,}070} \vs 810\newline (9 \vs 6 parries) \\
\addlinespace[4pt]

9 &
\adjustbox{valign=c,margin=0pt 2pt 0pt 2pt}{\includegraphics[width=2.9cm]{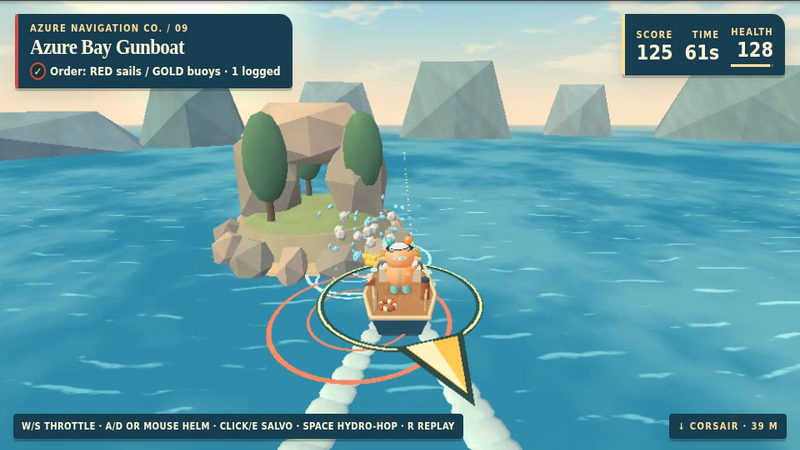}} &
\textbf{Azure Bay Gunboat}\newline\textcolor{jtMuted}{Single-Agent\newline Naval Gunboat Combat} &
Follow 20\,s admiralty order sinking ordered red/amber corsairs and collecting gold/cyan buoys while sparing green merchants. &
Steer 3rd-person gunboat helm across $52\,\text{m}$ bay, align bow cannon, evade 2.3\,s shore mortars, sea mines, and reefs, and hop rogue waves. &
Unbounded 75\,s score-attack (ends at 0\,HP). &
\textbf{1{,}318} \vs 0\newline (137 \vs 69\,HP) \\
\addlinespace[4pt]

10 &
\adjustbox{valign=c,margin=0pt 2pt 0pt 2pt}{\includegraphics[width=2.9cm]{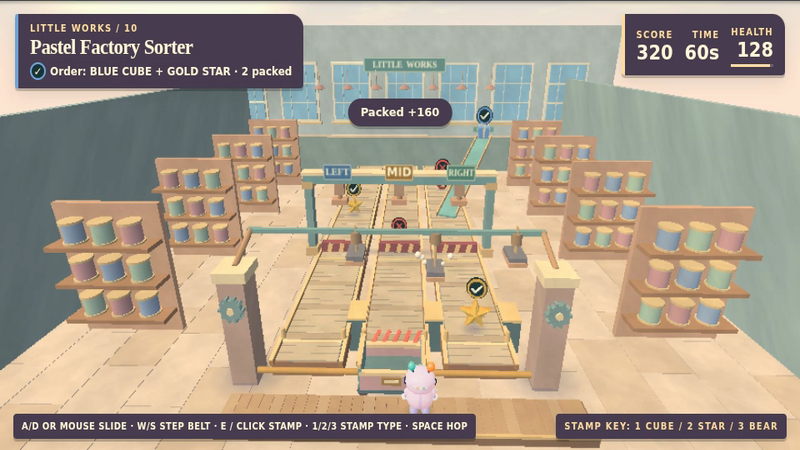}} &
\textbf{Pastel Factory Sorter}\newline\textcolor{jtMuted}{Single-Agent\newline Multi-Belt Workshop Sorting} &
Follow 20\,s work-order board packing 2 active gift types (blue cube, gold star, mint bear; optional \texttt{1}/\texttt{2}/\texttt{3} stamp bonus). &
Slide catcher across 3 conveyor belts ($\pm 2.55$\,m), dodge clockwork bombs and 2.2\,s steam presses, and hop sweeper bars. &
Unbounded 75\,s score-attack (ends at 0\,HP). &
\textbf{675} \vs 640\newline (62.3 \vs 58.8\,s) \\
\addlinespace[4pt]

11 &
\adjustbox{valign=c,margin=0pt 2pt 0pt 2pt}{\includegraphics[width=2.9cm]{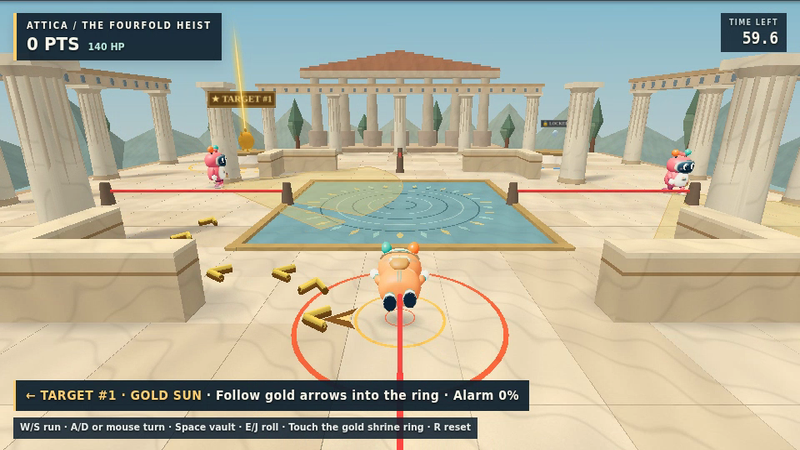}} &
\textbf{Sunlit Temple Stealth}\newline\textcolor{jtMuted}{Single-Agent\newline Rotating-Sightline Courtyard Stealth} &
Follow exact 4-step oracle sequence (gold sun, sapphire moon, emerald leaf, amethyst crown) while avoiding wrong altars. &
Navigate marble columns clear of rotating $110^\circ$ sentinel cones, cliff drops, and sun-strikes, and hop laser tripwires. &
Unbounded 75\,s score-attack (ends at 100\% alarm). &
\textbf{360} \vs 0\newline (75.0 \vs 61.3\,s) \\
\addlinespace[4pt]

12 &
\adjustbox{valign=c,margin=0pt 2pt 0pt 2pt}{\includegraphics[width=2.9cm]{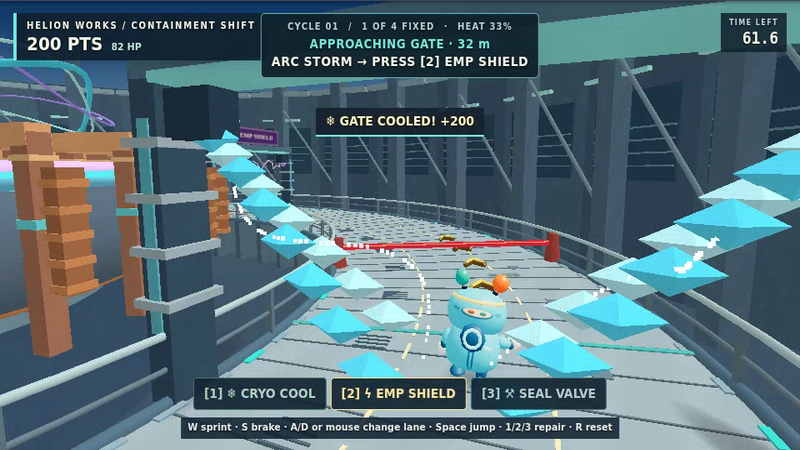}} &
\textbf{Tokamak Reactor Pulse}\newline\textcolor{jtMuted}{Single-Agent\newline Circular Reactor Diagnostics} &
Decode 4-stage diagnostic fault matrix mapping 4-sector telemetry to \texttt{1} Vent, \texttt{2} Cool, or \texttt{3} Sync consoles. &
Sprint circular 2-lane gantry, dodge 2.4\,s plasma cylinders, vault counter-rotating crimson lasers, and trigger key in gantry. &
Unbounded 75\,s score-attack (ends at 100\% heat). &
\textbf{2{,}000} \vs 420\newline (7 \vs 2 stages) \\
\midrule

13 &
\adjustbox{valign=c,margin=0pt 2pt 0pt 2pt}{\includegraphics[width=2.9cm]{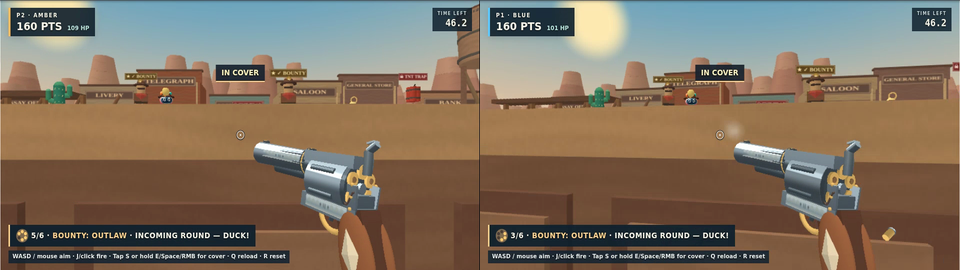}} &
\textbf{High-Noon Gallery Duel}\newline\textcolor{jtOrangeDark}{Competitive \texttt{1v1}\newline 1st-Person Shooting Gallery} &
Track 20\,s sheriff bounty poster (outlaws, gold bells, emerald cacti) to score and roll 2.3\,s dynamite barrels onto rival's lane. &
Pan and pitch revolver ($\pm 52^\circ$ yaw) without 3-miss overheat, shoot incoming barrels and raiders, avoid TNT decoys, or cover-duck. &
Rival KO (0\,HP) or uncapped score lead at 60\,s. &
0\textendash{}2 Loss\newline 675 \vs \textbf{1{,}325} agg. \\
\addlinespace[4pt]

14 &
\adjustbox{valign=c,margin=0pt 2pt 0pt 2pt}{\includegraphics[width=2.9cm]{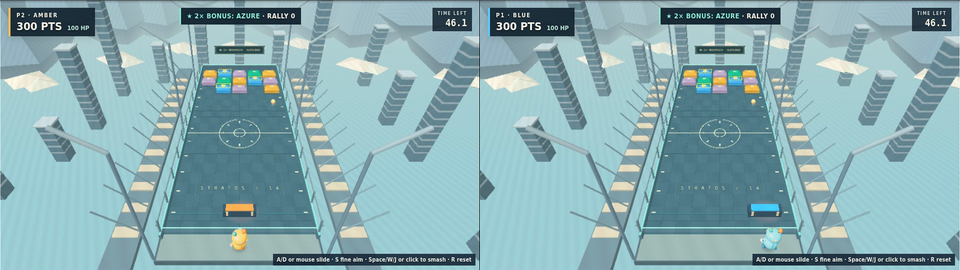}} &
\textbf{Orbital Volley Breakout Duel}\newline\textcolor{jtOrangeDark}{Competitive \texttt{1v1}\newline 3D Glass-Court Breakout} &
Match rotating 20\,s resonance color (emerald, gold, azure) on reshuffling strike pads to smash bricks and launch 2.2\,s meteors. &
Slide energy paddle laterally across 3 pads to chain power smashes while sidestepping wall-turret and rival meteor zones. &
Rival KO (0\,HP) or uncapped score lead at 60\,s. &
\textbf{JoyTwin 1\textendash{}0\textendash{}1 Win}\newline \textbf{3{,}200} \vs 2{,}800 agg. \\
\addlinespace[4pt]

15 &
\adjustbox{valign=c,margin=0pt 2pt 0pt 2pt}{\includegraphics[width=2.9cm]{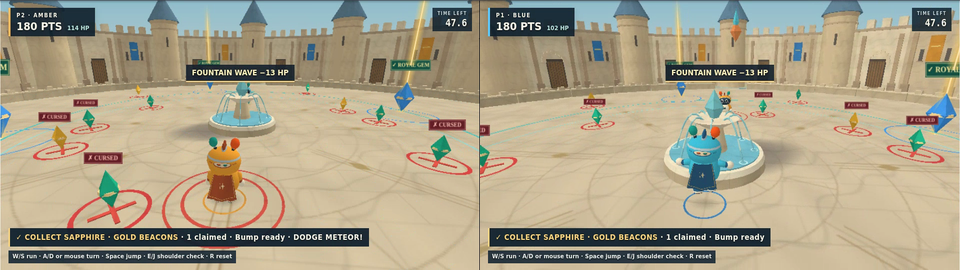}} &
\textbf{Sunlit Courtyard Gem Rush}\newline\textcolor{jtOrangeDark}{Competitive \texttt{1v1}\newline Castle Courtyard Free-Roam} &
Follow 20\,s royal decree collecting emerald, gold, or sapphire gems to drop 2.2\,s frost-fire meteors and shockwaves on rival. &
Steer freely inside the limestone plaza, stay clear of the outer moat and meteors, and jump fountain shockwave rings. &
Rival KO (0\,HP) or uncapped score lead at 60\,s. &
1\textendash{}1 Split\newline \textbf{1{,}290} \vs 395 agg. \\
\addlinespace[4pt]

16 &
\adjustbox{valign=c,margin=0pt 2pt 0pt 2pt}{\includegraphics[width=2.9cm]{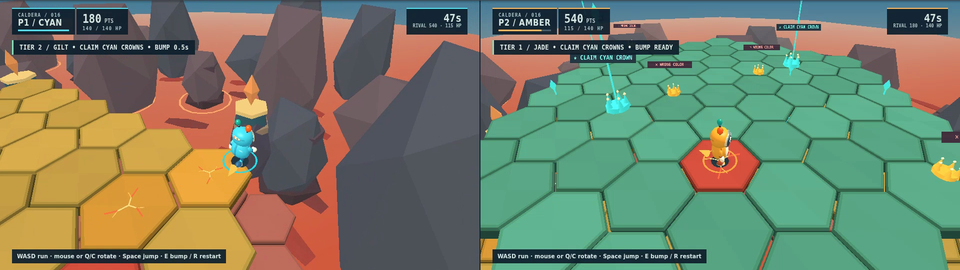}} &
\textbf{Hex-Collapse Showdown}\newline\textcolor{jtOrangeDark}{Competitive \texttt{1v1}\newline 3-Tier Crashing-Hex Survival} &
Collect rule-matching gold or cyan crowns (20\,s cycle) to trigger 4-hex shock-collapses ahead of rival while holding high-scoring tiers. &
Run continuously off 1.35\,s collapsing hexes, steer inside open cliff rims, leap gaps, and vault crimson fissure bars. &
Rival KO (0\,HP) or uncapped score lead at 60\,s. &
1\textendash{}1 Split\newline \textbf{1{,}980} \vs 1{,}080 agg. \\
\addlinespace[4pt]

17 &
\adjustbox{valign=c,margin=0pt 2pt 0pt 2pt}{\includegraphics[width=2.9cm]{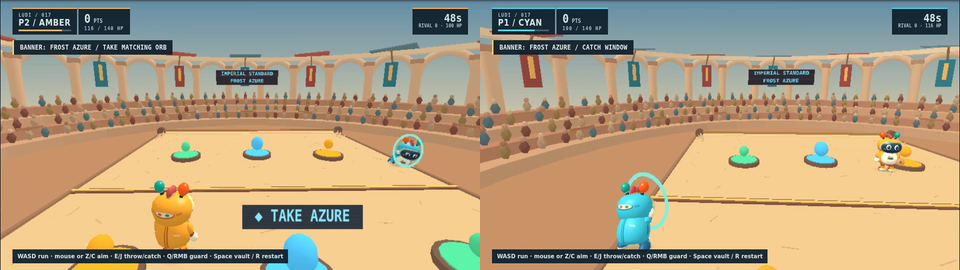}} &
\textbf{Colosseum Dodgeball Duel}\newline\textcolor{jtOrangeDark}{Competitive \texttt{1v1}\newline Arena Elemental Dodgeball} &
Follow 20\,s emperor's ball rule (gold, azure, jade) across 3 elemental pads to hurl 2.2\,s blazing dodgeballs at rival. &
Slide across the sandstone baseline dodging catapult/rival dodgeballs and anti-camp boulders while hopping spear-sweeps. &
Rival KO (0\,HP) or uncapped score lead at 60\,s. &
\textbf{JoyTwin 2\textendash{}0 Sweep}\newline \textbf{70} \vs 35 agg. \\
\addlinespace[4pt]

18 &
\adjustbox{valign=c,margin=0pt 2pt 0pt 2pt}{\includegraphics[width=2.9cm]{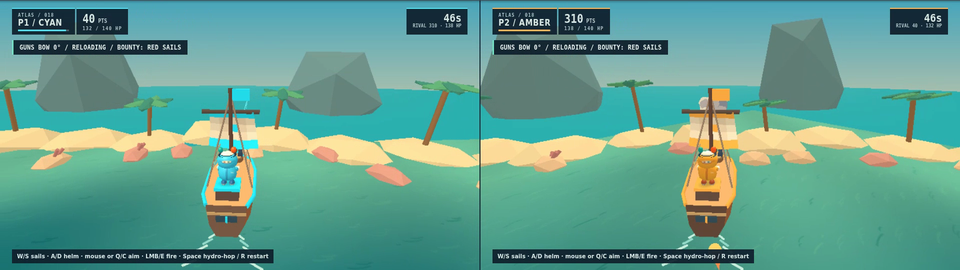}} &
\textbf{Lagoon Armada Duel}\newline\textcolor{jtOrangeDark}{Competitive \texttt{1v1}\newline Naval Gunboat Broadside} &
Track 20\,s admiral's bounty sails (crimson, gold, emerald) to sink matching pirate brigs or ram chests and fire broadside mortars. &
Sail within the open lagoon avoiding coral reefs and 2.3\,s mortars, align bow cannon volleys, and hydro-jump tidal shock-waves. &
Rival KO (0\,HP) or uncapped score lead at 60\,s. &
\textbf{JoyTwin 2\textendash{}0 Sweep}\newline \textbf{1{,}550} \vs 930 agg. \\
\addlinespace[4pt]

19 &
\adjustbox{valign=c,margin=0pt 2pt 0pt 2pt}{\includegraphics[width=2.9cm]{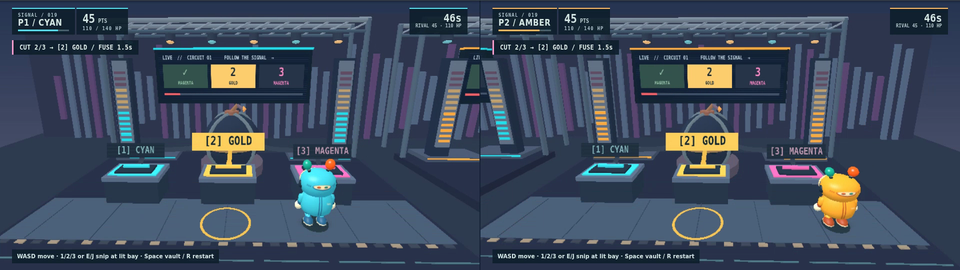}} &
\textbf{Hot-Wire Defusal Duel}\newline\textcolor{jtOrangeDark}{Competitive \texttt{1v1}\newline Multi-Console Logic Defusal} &
Match LED logic-board wire color (cyan \texttt{1}, gold \texttt{2}, magenta \texttt{3}) across reshuffling consoles to defuse and drop spark-bombs. &
Slide across 3 studio consoles, clear 2.2\,s overload bombs without lingering on wrong consoles, and hop sweeping studio laser arms. &
Rival KO (0\,HP) or uncapped score lead at 60\,s. &
\textbf{JoyTwin 1\textendash{}0\textendash{}1 Win}\newline \textbf{980} \vs 810 agg. \\
\addlinespace[4pt]

20 &
\adjustbox{valign=c,margin=0pt 2pt 0pt 2pt}{\includegraphics[width=2.9cm]{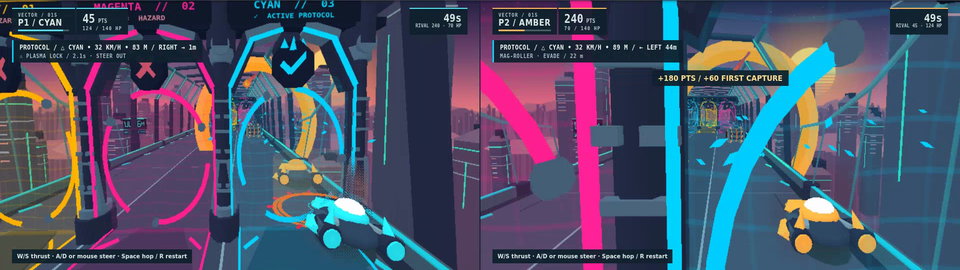}} &
\textbf{Hyper-Corridor Duel}\newline\textcolor{jtOrangeDark}{Competitive \texttt{1v1}\newline High-Speed Slalom} &
Decode 20\,s skyway protocol board (cyan, gold, magenta) faster than rival for first-capture bonus and 2.3\,s plasma strikes. &
High-speed 3-lane lateral slalom dodging rollers and rival plasma strikes while vaulting crimson hurdles to recharge HP and counter-attack. &
Rival KO (0\,HP) or uncapped score lead at 60\,s. &
\textbf{JoyTwin 2\textendash{}0 Sweep}\newline \textbf{785} \vs 470 agg. \\
\end{longtable}
\endgroup

\begin{table*}[htbp]
  \centering
  \footnotesize
  \setlength{\tabcolsep}{4.8pt}
  \renewcommand{\arraystretch}{1.06}
  \begin{adjustbox}{max width=\linewidth}
  \begin{tabular}{@{}lcccccc@{}}
    \toprule
    Single-Agent 3D Game & \makecell{\joytwin Score\\(Duration)} & \makecell{\vista Score\\(Duration)} & \makecell{Final HP\\(\joytwin : \vista)} & \makecell{\executor Applied\\Steps} & \makecell{In-Flight \planner\\Overlap} & \makecell{Median Latency\\\planner \textbar\ \executor} \\
    \midrule
    \emph{Mediterranean Bounty Gallery} & \best{2{,}190} (75.0\,s) & 1{,}450 (75.0\,s) & 122 : 96 & 56 & 56 (100.0\%) & 5.97\,s \textbar\ 246\,ms \\
    \emph{Canyon Flak Turret} & \best{3{,}300} (64.5\,s) & 2{,}505 (49.5\,s) & 0 : 0 & 99 & 96 (97.0\%) & 6.72\,s \textbar\ 249\,ms \\
    \emph{Sunlit Breakout Court} & \best{865} (44.8\,s) & 810 (41.4\,s) & 0 : 0 & 87 & 87 (100.0\%) & 5.88\,s \textbar\ 242\,ms \\
    \emph{Alpine Ice Goalie} & 300 (44.6\,s) & \best{550} (44.5\,s) & 0 : 0 & 94 & 89 (94.7\%) & 5.79\,s \textbar\ 243\,ms \\
    \emph{Coral Atoll Treasure Run} & 180 (75.0\,s) & \best{840} (75.0\,s) & 104 : 86 & 147 & 143 (97.3\%) & 5.62\,s \textbar\ 245\,ms \\
    \emph{Meadow Shepherd} & \best{2{,}020} (75.0\,s) & 1{,}450 (75.0\,s) & 62 : 89 & 117 & 117 (100.0\%) & 6.37\,s \textbar\ 249\,ms \\
    \emph{Magma Stepping Stones} & \best{405} (39.4\,s) & 360 (75.0\,s) & 0 : 5 & 72 & 62 (86.1\%) & 5.35\,s \textbar\ 245\,ms \\
    \emph{Dojo Blade Parry} & \best{1{,}070} (50.4\,s) & 810 (42.4\,s) & 0 : 0 & 80 & 77 (96.2\%) & 6.38\,s \textbar\ 240\,ms \\
    \emph{Azure Bay Gunboat} & \best{1{,}318} (75.0\,s) & 0 (75.0\,s) & 137 : 69 & 68 & 65 (95.6\%) & 5.99\,s \textbar\ 235\,ms \\
    \emph{Pastel Factory Sorter} & \best{675} (62.3\,s) & 640 (58.8\,s) & 0 : 0 & 116 & 108 (93.1\%) & 6.55\,s \textbar\ 243\,ms \\
    \emph{Sunlit Temple Stealth} & \best{360} (75.0\,s) & 0 (61.3\,s) & 24 : 0 & 127 & 127 (100.0\%) & 6.37\,s \textbar\ 245\,ms \\
    \emph{Tokamak Reactor Pulse} & \best{2{,}000} (36.5\,s) & 420 (31.7\,s) & 0 : 0 & 50 & 40 (80.0\%) & 4.97\,s \textbar\ 253\,ms \\
    \midrule
    \oursrow \textbf{Total / Aggregate (12 Games)} & \best{14{,}683} (10\textendash{}2\textendash{}0) & 9{,}835 (2\textendash{}10\textendash{}0) & \best{449 : 345} & 1{,}113 & \best{1{,}067 (95.9\%)} & 5.98\,s \textbar\ 245\,ms (2.20\,Hz) \\
    \bottomrule
  \end{tabular}
  \end{adjustbox}
  \caption{\textbf{Per-game single-agent scores and dual-system execution telemetry.} Across all 12 single-agent 75\,s score-attack 3D games (\executor active in 12/12 runs), \joytwin executes 95.9\% (1{,}067/1{,}113) of its applied \executor steps while a \planner request is in flight, sustaining a 2.20\,Hz realized delegated cadence (244.7\,ms median per-episode \executor latency \vs 5.98\,s median \planner latency).}
  \label{tab:app_web3d_telemetry}
\end{table*}

\end{document}